\documentclass[10pt, a4paper, twocolumn]{article}

\usepackage[T1]{fontenc}
\usepackage[utf8]{inputenc}
\usepackage{lmodern}
\usepackage{microtype}
\usepackage{geometry}
\usepackage{setspace}
\usepackage{titlesec}
\usepackage{abstract}
\usepackage{booktabs}
\usepackage{array}
\usepackage{multirow}
\usepackage{caption}
\usepackage{hyperref}
\usepackage[round,authoryear]{natbib}
\usepackage{csquotes}
\usepackage{parskip}
\usepackage{fancyhdr}
\usepackage{amsmath}
\usepackage{amssymb}
\usepackage{url}
\usepackage{graphicx}
\usepackage{placeins}

\titleformat{\section}{\large\bfseries}{\thesection}{0.8em}{}
\titleformat{\subsection}{\normalsize\bfseries}{\thesubsection}{0.6em}{}
\titleformat{\subsubsection}{\normalsize\itshape}{\thesubsubsection}{0.6em}{}
\titlespacing*{\section}{0pt}{1.4em}{0.6em}
\titlespacing*{\subsection}{0pt}{1.0em}{0.4em}
\titlespacing*{\subsubsection}{0pt}{0.8em}{0.3em}

\hypersetup{
  colorlinks=true,
  linkcolor=black,
  citecolor=black,
  urlcolor=blue,
  pdftitle={Morphological Productivity of LLM Italian Neologisms in a Reverse Dictionary Task},
  pdfauthor={Kaitlin Zahendra, Giohanna Pennella, Mattia Bressan}
}

\begin{document}

\twocolumn[{%
  \begin{center}
    {\LARGE\bfseries Possible Words: Morphological Productivity of LLM Italian Neologisms\\[0.3em]
    in a Reverse Dictionary Task\par}
    \vspace{1.0em}
    {\normalsize Kaitlin Zahendra \quad Carmen Giohanna Pennella \quad Mattia Bressan\par}
    \vspace{0.3em}
    {\small University of Trento - CIMeC\par}
    \vspace{0.2em}
    {\small\ttfamily\{kaitlin.zahendra, carmen.pennella, mattia.bressan\}@studenti.unitn.it\par}
    \vspace{0.3em}
  \end{center}
  \vspace{1.6em}
  \begin{abstract}
  \vspace{0.6em}
  \noindent
  We assess morphological productivity of LLM Italian neologisms in a Reverse Dictionary task, using human evaluation to assess the plausibility of the generated words, in an attempt to correlate high plausibility ratings with the types of morphological word formation strategies most prevalent in an existing corpus of human neologisms. The results show that, even though plausibility ratings did not relate directly with word formation strategies, the significant difference in plausibility found between the generations of the two LLM models employed may shed light on possible factors of neologistic plausibility.
  \end{abstract}
  \vspace{0.6em}
  \hrule
  \vspace{1em}
}]

\section{Introduction}

The generative creativity of a language can be seen not only in new expressions never heard before (\textit{``The masked capybara chose Shuko outlets for the neighboring anthill''}), but also from invented words, namely “neologisms”. Such lexemes, which provide human language with an essential mechanism to encode new concepts, not only are restricted to a language’s open-class words, but are also created following its inherent internal structure. \citet{pinter2020} propose a linguistic taxonomy that separates neologisms into three main categories:

\begin{enumerate}
  \item \textbf{Lexical neologisms} --- words representing new concepts
        (e.g.\ \textit{`long covid'});
  \item \textbf{Morphological neologisms} --- blending of existing subwords
        (e.g.\ \textit{`doomscrolling'});
  \item \textbf{Semantic neologisms} --- existing words that convey a new meaning or
        sense (e.g.\ \textit{`woke'}).
\end{enumerate}

While human neologistic creativity has been satisfyingly defined over time, LLM neologistic creativity in generation and understanding is still being explored, with the applied goal of inference of previously-unseen data and detection of shifting semantics of an existing word \citep{wu2025}. However, the statistical power of large language models provides a different angle to explore: a large-scale production of neologisms by these models, in fact, can instantly generate datasets using observed structures in human language and allow researchers, through the snap judgment of a native speaker, to infer at a morphological level which elements contribute to the “word-likeliness” of a word.

Modern pre-trained LLMs have been proven capable of providing phonotactically and lexically plausible neologisms \citep{wu2025} due to the statistical quantification of the surface structure of human language.  But do their statistically-based word-formation strategies produce the most plausible neologisms when compared to human-coined words?  And what are, specifically, the characteristics that make any neologism highly plausible?

This pilot study investigates the production mechanisms of neologisms in Italian, generated by both humans and large language models, with the goal of analyzing not only the source of the word in regards to its plausibility rating, but the characteristics of the word itself. We hypothesize that human evaluations of plausibility, regardless of word source, correspond to words that employ more productive (and therefore more frequent) word formation strategies inferred from a corpus of Italian neologisms.

\section{Related Literature}

The generation and understanding of neologisms in language models has been gradually expanding as a research topic, since current performance indicates the capability of lexical, morphological, and phonotactic generalization. Benchmarks for the understanding of neologisms \citep{zheng2024} show that transformer-based models reach low performance in machine translation tasks containing 2-3 year old neologisms. Focusing on semantics, \citet{malkin2021} set GPT-created definitions for new human-coined words side-by-side with human-generated definitions and submitted them for human evaluation, showing that humans preferred GPT definition in 40\% of cases. \citet{ozbal2012} show the centrality of morphology through their rule-based neologism machine, since the portion of outputs inconsistent with morphological restrictions was consistently rated as unsuccessful.

Phonotactically, \citet{kilicc2012} built a bi-gram model of Turkish phonotactics that predicted human evaluation of human-coined nonce words in 87\% of cases. Finally, \citet{ciaccio2025} sought to evaluate lexical generation in a Reverse Dictionary Task on a family of fine-tuned T-5 models, using human evaluation as the measure of their ability to create plausible Italian neologisms. The current literature, as it stands, leaves open the analysis of the particular linguistic constructions, in any of the aforementioned fields, that contribute to high human evaluation of neologisms.

\section{Data}

The present study relies on a manually curated subset of \textit{Slengo.it}, a crowdsourced repository of contemporary Italian youth slang. This particular dataset was chosen for two reasons: first, it provides a consistent sampling of Italian-only neologisms, particularly relevant in a context in which the majority of neologisms entering the Italian language are based on English \citep{Szantyka2025}; second, it was likely to be absent from the training data of the models employed in the project, based on the results obtained from a cloze task on the contexts present in \href{https://slengo.it/}{Slengo.it}, with the key neologism masked.

The dataset serves three purposes:
1)~identifying productive word-formation patterns, 
2)~providing linguistic information for the analysis of generated lexemes,
3)~supplying the semantic definitions used as prompts for lexical generation.
As the original dataset contains more than 10.000 entries, heavily diversified according to multiple variables (shape and origin of the entry, lexical category, underlying structure, etc.), the preprocessing of the relevant items for the experiment was implemented manually, as to assure a high level of accuracy and precision related to their specific variations. 
The function exploited for the scraping of Slengo can be found in the \href{https://github.com/MattiaBress001/Computational-Linguistic-Project.git}{GitHub repository}.

\subsection{Slengo Data}

Given the non-trivial amount and high diversity of the items, the manual revision was
implemented through two steps: (1)~selection of the relevant items and (2)~their
corresponding annotation.

\subsubsection{Selection}

Given the focus on single Italian lexemes, the first step of data preparation focused on the removal of non-target elements, such as phrasal and dialectal entries. A thorough analysis of the remaining data led to the individuation of 4 macro-categories related to neologism creation:

\begin{enumerate}
  \item \textbf{English terms}, intact under both morphological and semantical aspects (shape and meaning left unchanged).
  \item \textbf{Mixed terms}, containing both English and Italian and belonging to the more general phenomenon of \textit{Italinglese}, , defined as "the Italian language as used in certain contexts and environments, characterized by the frequent and arbitrary use of English terms and phrases" \citep{hoepli}.
  \item \textbf{Reused terms}, characterized by the reuse of an existing and established Italian word under a new definition.
  \item \textbf{Italian neologisms}, created through Italian stems and Italian derivational processes.
\end{enumerate}

Since the aim of the study was to investigate lexical innovation emerging from native Italian morphological processes, entries involving direct borrowings or mixed Italian-English formations were excluded. The fourth category, identified as the only one of interest, led to a total of 1281 working items.

\subsubsection{Annotation}

The selected Italian neologisms were annotated starting from the individuation of the lexical categories to the selection of the morphological processes identifiable in each. All found lexical categories, together with their respective number of items, are represented in the following list:

\begin{enumerate}
  \item Verbs (V): 330 items
  \item Nouns (N): 620 items
  \item Nominalized adjectives: 158 items
  \item Adjectives (A): 164 items
\end{enumerate}

As they constitute the largest lexical category in the dataset and exhibit the widest variety of productive word-formation mechanisms, Nouns were selected as the focus of the experiment. A review of their main morphological trends, together with an analysis of each, is represented in the tables below; the same data related to the other categories can be found in the \href{https://github.com/MattiaBress001/Computational-Linguistic-Project.git}{GitHub repository}.

The most popular neologistic trends identified were: 1)~Compounds, 2)~Denominal nouns (nouns derived from other nouns through specific derivational suffixes), and 3)~Alterative nouns (nouns derived from other nouns, verbs or adjectives through specific derivational suffixes containing an inherent "judgmental" meaning, either positive or negative). 

The largest categories overall were reused terms (ignored for the sake of the analysis) and miscellaneous entries, which consisted of lexical innovations whose formation could not be reliably assigned to any derivational or compositional process. This last category was exploited for the extraction of the definitions used for the generation of a novel set of Italian neologisms.

\begin{table*}[ht]
\centering
\caption{Noun macro-categories in the Slengo dataset}
\label{tab:macro}
\begin{tabular}{lrrr}
\toprule
\textbf{Category}       & \textbf{N} & \textbf{\% Nouns} & \textbf{\% Dataset} \\
\midrule
Reuses                  & 133 & 21.5\% & 10.5\% \\
Miscellaneous           & 133 & 21.5\% & 10.5\% \\
Compounds               & 120 & 19.4\% &  9.4\% \\
Denominal nouns         &  59 &  9.5\% &  4.6\% \\
Alterative nouns        &  53 &  8.5\% &  4.2\% \\
Abbreviations           &  43 &  6.9\% &  3.4\% \\
Deverbal nouns          &  33 &  5.3\% &  2.6\% \\
Misspellings            &  28 &  4.5\% &  2.2\% \\
Deadjectival nouns      &  18 &  2.9\% &  1.4\% \\
\bottomrule
\end{tabular}
\end{table*}

\begin{table*}[ht]
\centering
\caption{Suffix distribution within noun subcategories}
\label{tab:suffixes}
\begin{tabular}{ll @{\hspace{2em}} ll @{\hspace{2em}} ll @{\hspace{2em}} ll}
\toprule
\multicolumn{2}{c}{\textbf{Deverbal} ($N=33$)} &
\multicolumn{2}{c}{\textbf{Denominal} ($N=59$)} &
\multicolumn{2}{c}{\textbf{Deadjectival} ($N=18$)} &
\multicolumn{2}{c}{\textbf{Alterative} ($N=53$)} \\
\cmidrule(lr){1-2}\cmidrule(lr){3-4}\cmidrule(lr){5-6}\cmidrule(lr){7-8}
Suffix & \% & Suffix & \% & Suffix & \% & Suffix & \% \\
\midrule
\textsc{-ata}    & 30.3 & \textsc{-ata}  & 35.6 & \textsc{-ismo} & 44.4 & \textsc{-one}   & 43.4 \\
\textsc{-zione}  & 15.2 & \textsc{-ista} & 32.2 & \textsc{-tà}   & 38.9 & \textsc{-ino}   & 20.8 \\
\textsc{-mento}  & 12.1 & \textsc{-aro}  & 15.3 & \textsc{-ezza} & 16.7 & \textsc{-etto}  & 11.3 \\
\textsc{-anza}   & 12.1 & Others         & 16.9 &                &      & \textsc{-accio} &  3.8 \\
Others           & 30.3 &                &      &                &      & Others          & 20.7 \\
\bottomrule
\end{tabular}
\end{table*}

\subsection{Generated Data}

To analyze the underlying variables related to human plausibility of lexical innovations, three types of generations were exploited: 
1)~\textbf{automatized generations}, induced through API calls on two distinct LLM models (Gemma~4~e4b and Gemini~2.5~Flash);
2)~\textbf{random generations}, created through a function concatenating bi-grams extracted from existing Italian words; 
3)~\textbf{human generations}, created by two of the authors of the present project. Both the function implemented for the random generations and the complete list of definitions used can be found in the \href{https://github.com/MattiaBress001/Computational-Linguistic-Project.git}{GitHub repository}.

\subsubsection{Automatized Generations}

The automatized lexemes were generated through two LLM models: Gemma~4~e4b, an open-weight model shown to perform highly on several linguistic tasks based on Standard Italian \citep{magnini2025}, and Gemini~2.5~Flash, a commercial model mainly available through its public interface. The comparison between the two models was intended to assess whether different language models converge towards similar lexical innovation strategies when presented with identical semantic prompts.

Both models were induced through APIs for two different reasons: 
1)~to manually set and control their generation parameters (Gemma~4~e4b: Temperature~1, Thread~CPU~6, Top-K~64, Repetition Penalty~1.1, Top-P~.95, Min-P~.05; Gemini~2.5~Flash: Temperature~1, Top-K~64, Repetition Penalty~1.1, Top-P~.95; Thread and Min-P are not customizable); and 
2)~to avoid, in the case of Gemini~2.5~Flash specifically, possible confounds related to the use of the public interface, whose related generations are not replicable and consistent due to the impossibility of controlling their inherent parameters.

The lexical generations were induced through the following prompt, chosen among different tested versions due its positive performance and replicated in both models for the sake of consistency:

\begin{quote}
\textit{Sei un giovane madrelingua italiano. Genera una nuova parola che non esiste in
italiano per la seguente definizione: [DEFINIZIONE]. Rispondi solo con la parola richiesta.}
\end{quote}

Importantly, no information concerning the desired word-formation strategy or lexical
category was provided.

\subsubsection{Random Generations}

The random generations were intended to provide a phonotactic baseline bleached of morphology and lexical content. To achieve this, a total of 150 italian nouns extracted from \textit{Wikizionario} were first segmented into bigrams overlapping by one;  then, a random sample of 3 to 5 of the obtained bigrams was selected for the consequent concatenation into words.  Out of the resulting generations, the ones that were phonotactically plausible were manually handpicked to include in the dataset.

\subsubsection{Human Generations}

Given the moderate amount of definitions, human baselines were produced independently by two native Italian speakers (the authors), who generated novel lexical items solely from the provided definitions. To minimize possible priming effects introduced during dataset annotation, the generation task was performed one week after the annotation phase had been completed.

\section{Methods: Reverse Dictionary Task}

\begin{figure}[t]
  \centering
  \includegraphics[width=\columnwidth]{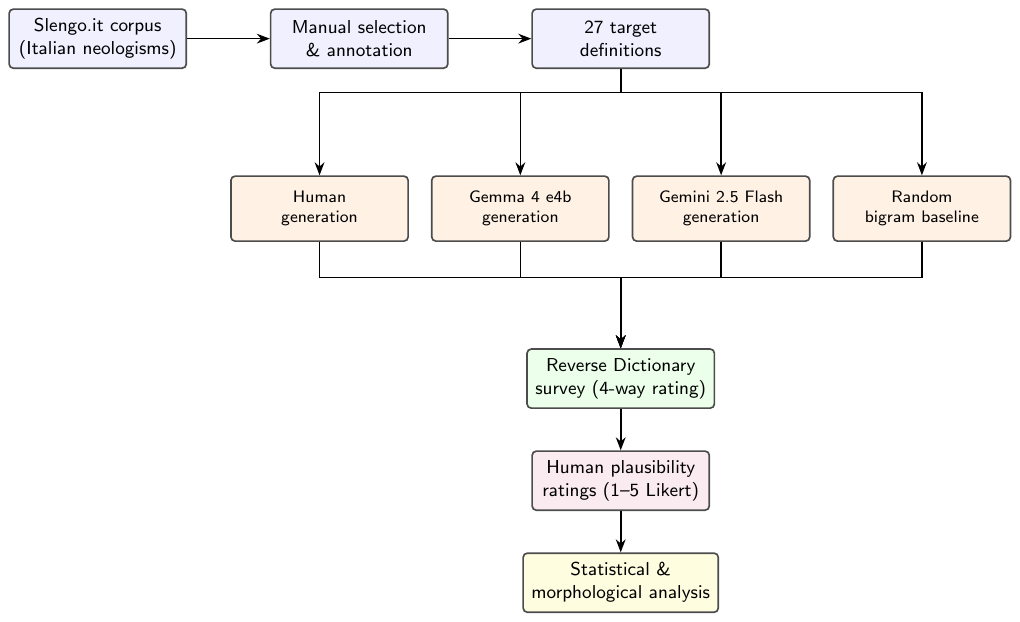}
  \caption{Overview of the experimental pipeline: curation of the Slengo corpus, extraction of target definitions, generation of candidate words from four sources (Human, Gemma~4~e4b, Gemini~2.5~Flash, and a random bigram baseline), collection of plausibility ratings via the Reverse Dictionary survey, and subsequent statistical and morphological analysis.}
  \label{fig:methodsdiagram}
\end{figure}

\subsection{Experiment}

The Reverse Dictionary Task \citep{ciaccio2025} is typically a test of lexical/conceptual inference in large language models. For our purposes, it provides conceptual alignment for the neologisms, allowing us to partially control for semantic coherence as a factor in plausibility judgments. It also gives the human evaluator a task to focus on, rather than making plausibility judgments in a vacuum. For the experiment, each definition was matched with its LLM or human-generated word, and then a randomly-generated word was selected to complete the set of four. The random words were selected to provide a lower baseline, and the human-coined words the gold standard.

\subsection{Survey Design}

\begin{figure}[t]
  \centering
  \includegraphics[width=\columnwidth]{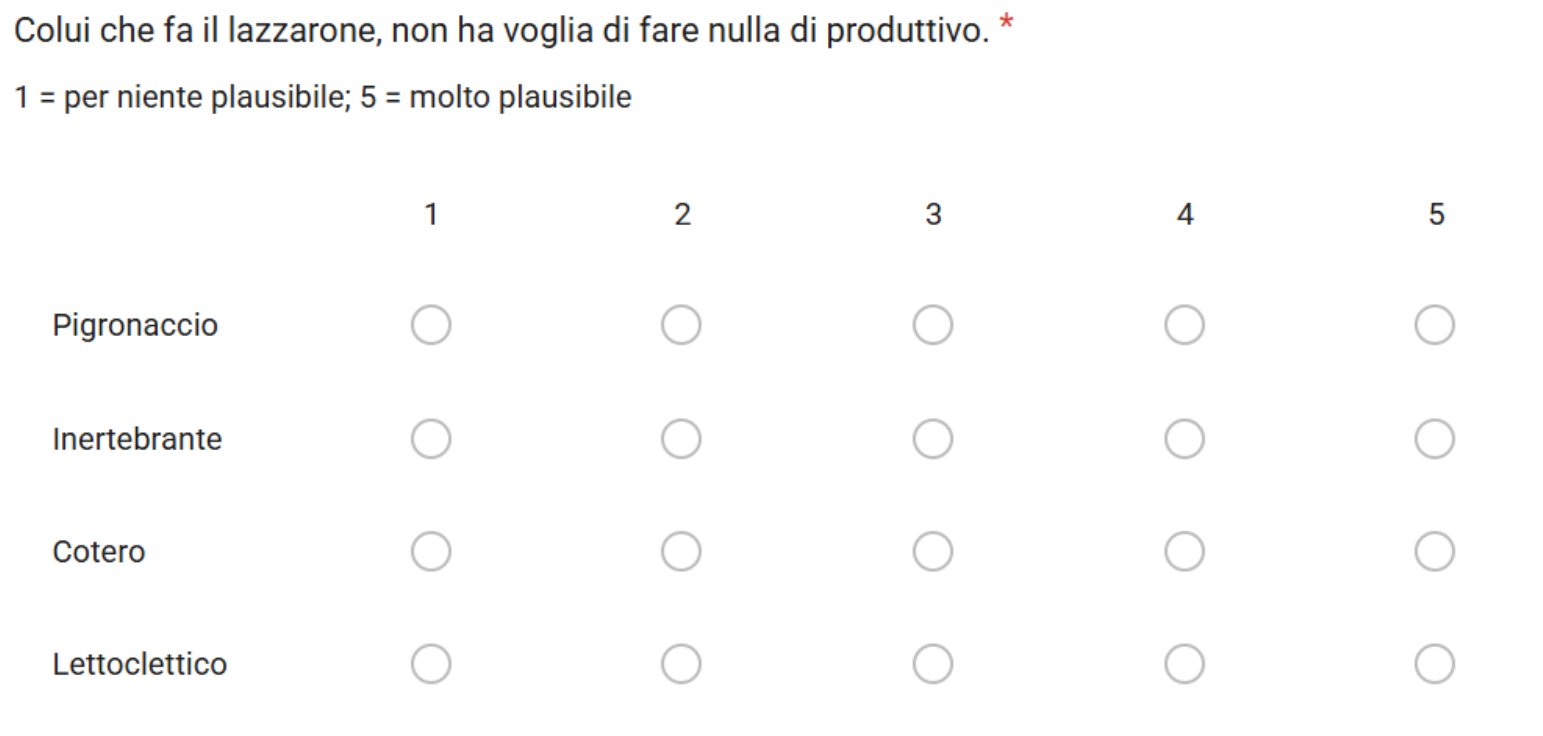}
  \caption{Example survey question.}
  \label{fig:surveyexample}
\end{figure}

The resulting data from the Reverse Dictionary Task, along with the Random generations, was compiled in a survey. Each survey question presented the participant with the definition, and then the four generated words from the four sources (Random, Human, Gemma~4~e4b, Gemini~2.5~Flash) randomly displayed. The participant was asked to rate each of the four words for plausibility with respect to the given definition, on a Likert scale from 1 to 5. A question from one of the surveys is shown as example in Figure~\ref{fig:surveyexample}.

To avoid respondent fatigue, the survey was split into three versions. Three definition
questions were present in each version as a control, and the remaining definition questions were distributed across versions, for a total of 11 definition questions (44 words) per version. Each survey version collected observations from 32 native Italian speakers, yielding 32 observations per version word and 96 observations per control word. The ratings were averaged to give each individual word a mean rating, and standard deviation was calculated to measure agreement. The mean ratings and standard deviations for the control words were compared and found to be consistent across versions, signifying no major differences among respondent groups. Therefore, only the ratings for Version~A were retained, in order not to skew the number of observations per word.

The average and standard deviation of ratings for each respondent were calculated to check for a reasonable spread across the observations. No observations were discarded based on suspicious results (e.g., the same rating for every word).

\section{Results}

\subsection{Word Source}

\begin{figure}[t]
  \centering
  \includegraphics[width=\columnwidth]{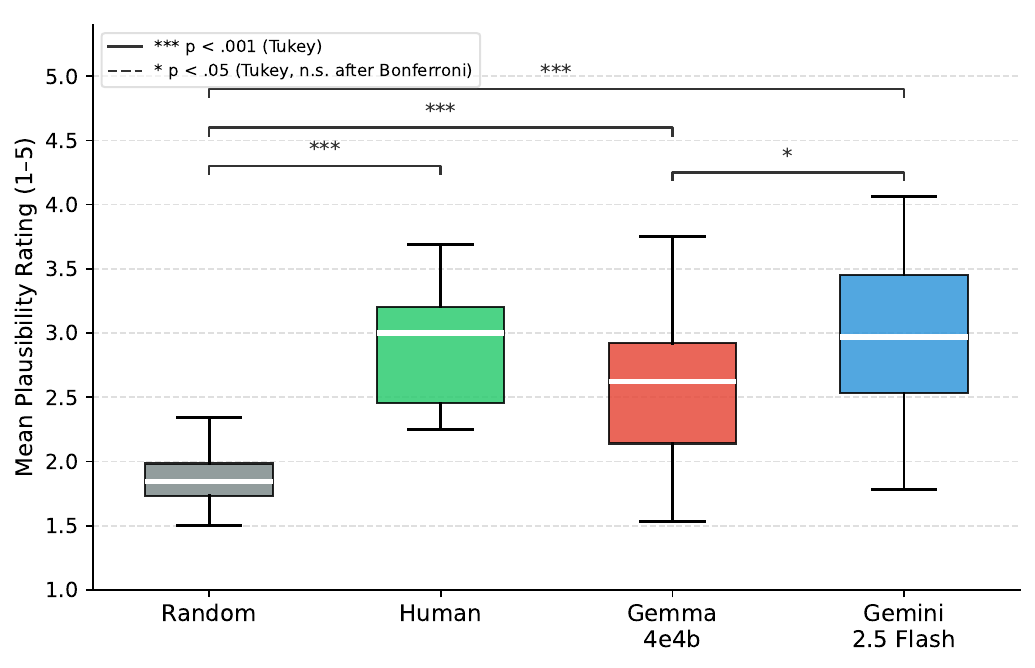}
  \caption{Plausibility ratings by word source. Boxes show median and IQR; whiskers
    extend to min/max. Brackets indicate significant post-hoc pairwise differences
    (Tukey correction): $^{***}p < .001$, $^{*}p < .05$.}
  \label{fig:boxplot}
\end{figure}

The mean ratings of each word were averaged by word source (Random, Human, Gemma~4~e4b, Gemini~2.5~Flash). The distribution is shown in Figure~\ref{fig:boxplot}.
A one-way ANOVA showed a significant difference between the sources ($F(3,104) = 15.07$, $p < .001$). Post-hoc $t$-tests (two-tailed, Tukey correction) showed a significant and expected difference ($p < .00001$) between the Random words and the other three sources. Importantly, a significant difference was found between the Gemma and the Gemini groups ($p = .007$), with the higher plausibility attributed to Gemini.

\subsection{Morphological Analysis}

\begin{figure*}[t]
  \centering
  \includegraphics[width=\textwidth]{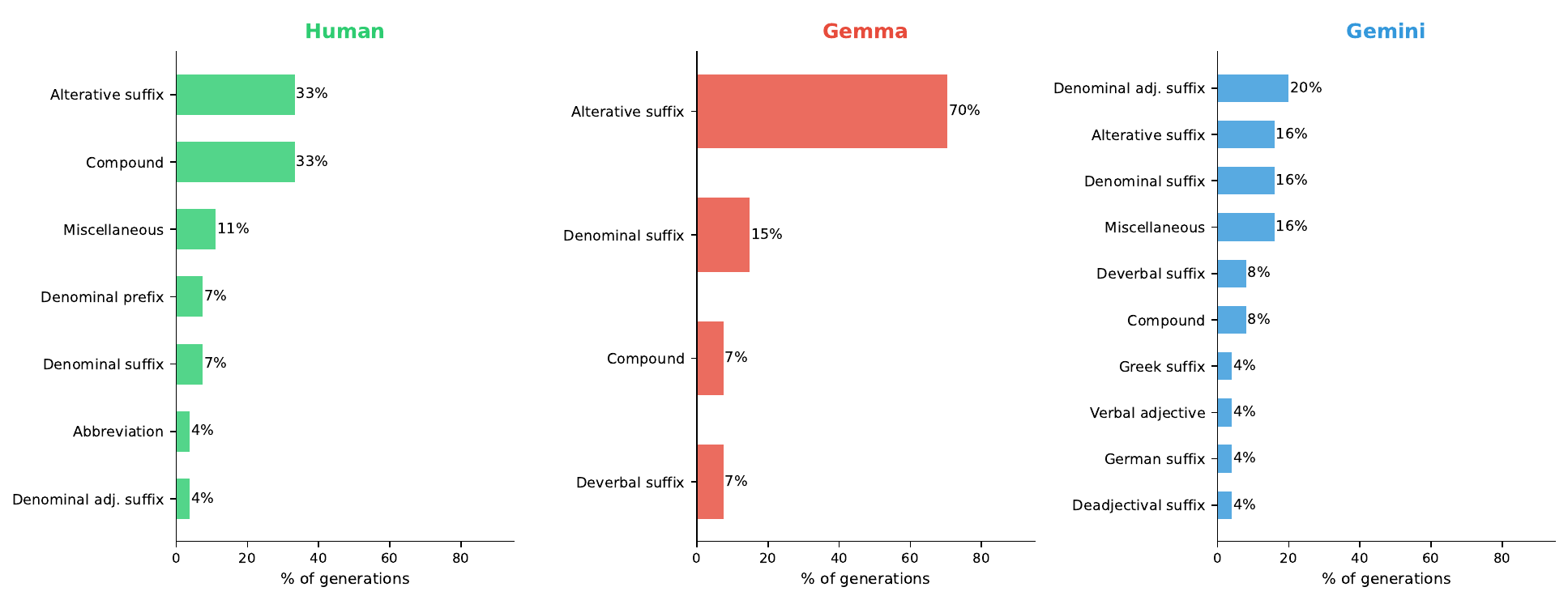}
  \caption{Morphological pattern frequency per generation source, expressed as percentage of total words produced by that source. Panels are independently sorted by frequency.}
  \label{fig:patternfreq}
\end{figure*}

The following section focuses on the qualitative and morphological analyses of the human and automatized generations. The random generations, deprived of coherent morphology and semantics, were excluded from this analysis. Figure~\ref{fig:patternfreq} shows the distribution of morphological patterns across the three non-random generation sources, and Figure~\ref{fig:ranked} provides word-level detail sorted by plausibility rating.

\subsubsection{Human Generations}

The human generations are relatively diverse in morphological innovational patterns employed. Out of 27 total entries, the most productive ones were alterative suffixes and compounds (representing, altogether, 66.6\% of the total; see Figure~\ref{fig:patternfreq}). They were also the most aligned to the macro-categories inferred from the Slengo data, with a predominance of the alterative suffixes \textsc{-one}, \textsc{-ino}, and \textsc{-accio} (with less use of the alterative \textsc{-etto}).

\subsubsection{Gemma Generations}

The generations induced from Gemma, differently from both human and Gemini-induced generations, showed a  limited variability in morphological innovational patterns employed (4 in total). Interestingly, alterative suffixes were heavily used, being present in 19 out of 27 total entries (70,4\% of the generations) and also completely aligned with all alterative suffixes found in the Slengo data. A possible explanation for this behavior can be attributed to the type of task employed: the reverse dictionary prompts, mostly focused on specific kinds of people, probably elicited pejorative/humorous representations, easily representable with alterative suffixes.

\subsubsection{Gemini Generations}

Out of all types of generations, the Gemini-induced ones were the most diverse in morphological patterns identified (10 in total), with a clear preference for denominal adjectival suffixes. Although the part-of-speech category was not constrained in the LLM prompts, nouns were expected given the nature of the definitions. Out of the 27 generated entries, \textit{Irrisoluto} and \textit{Florilegio} were categorized as spurious, being both existing words in the Italian dictionary, while 9 entries were categorizes as "errors" due to the ungrammaticality rising from the misuse of specific derivational patterns; the full list is given in Figure~\ref{fig:errors}.

Considering the term \textit{tremaroso} as an example: the suffix \textsc{-oso} is usually attached to nouns to create adjectives; clear and common examples are \textit{peloso} (whose stem is \textit{pelo}, fur) and \textit{noioso} (whose stem is
\textit{noia}, boredom). In this case, though, the identified stem is a verb, namely \textit{tremare}. Other examples are \textit{Bufoneide} and \textit{Trussardo}: the first one, used to define \textit{something that is both funny and false} erroneously contains the suffix \textsc{-eide}, an uncommon Greek suffix used to form feminine nouns derived from proper names, with the meaning of \textit{the deeds, vicissitudes, or history of...} (such as \textit{Eneide}); the second one, used to define \textit{someone that dresses out of fashion}, contains the suffix \textsc{-ardo}, a peculiar german suffix usually attached to nouns that over time has come to express a negative meaning (e.g. \textit{bugiardo}, \textit{testardo}, \textit{codardo}): the issue is represented not by the inherent semantics, coherent with the intended expression, but the stem of the word itself, which seems impossible to reconstruct (\textit{*trusso} and possible derivations do not exist). Moreover, the high variety of patterns is not aligned with the data inferred from Slengo.

\subsection{Human Evaluation}

The following paragraph focuses on the plausibility ratings obtained from the implemented survey, analyzed through the lens of the morphological inferences discussed above.  A one-way ANOVA did not find any significant difference between the average ratings per morphological category. Figure~\ref{fig:morphstats} plots the mean plausibility rating for each morphological pattern broken down by source, allowing cross-source comparison where patterns overlap.

The distribution of individual rating scores (1--5) across sources is illustrated in Figure~\ref{fig:ratingdist}. Random words are dominated by ratings of 1 and 2, while Human and Gemini words show a substantially higher proportion of ratings of 4 and 5, confirming the ANOVA result.

The first finding is most peculiar within the Gemini generations: the most popular pattern, in fact, mostly corresponds to the identified morphological errors  This result seems to suggest a non-linear relationship between grammaticality and plausibility: human raters may accept phonologically plausible but morphologically incorrect forms.

\section{Discussion}

Contrary to expectations, an explicit morphological pattern directly relatable to word plausibility could not be found: the most plausible overall word source, Gemini, diverged the most from the corpus-based distribution of human morphological patterns, going against the hypothesis that plausibility would be connected to more productive and frequent patterns in human language.  This finding alone seems to point to a variable that contributes to human judgments of neologistic plausibility more than productivity: creativity. This is supported by the convention that non-linguist native speakers, when asked for explicit linguistic judgements, tend to rely on how well a word “sounds” as a basic metric. This heuristic of linguistic competence, when associated with felicitous grammar, leads to adherence to structure norms, but the same mechanism does not apply to neologisms, as a lexeme that ‘sounds better’ could be less adherent to the expected norms.
\citep{giora2004} Optimal Innovation Hypothesis posits that messages are more appealing when they strike a balance between adherence to language norms and unexpectedness or novelty.
\textit{Ciaccio et al.}’s ongoing study (unpublished) is currently exploring the metric of the Optimal Innovation Hypothesis with regards to LLM generated neologisms: their current findings suggest that neologisms evaluated by humans are rated most highly when they hit this same balance.

\section{Limitations}

The primary limitation of the present study is related to size: a larger number of generations and respondents would have made the results clearer and more generalizable to the structure of the Italian language and the preferences of Italian speakers. Moreover, while human evaluation is a standard metric for neologisms, the survey employed for the experiment did not force a specific rating, a choice that allowed for both freedom and subjectivity, and therefore less agreement.

A computational analysis together with a qualitative morphological one, which were out of the scope of this project, could have shed light on the features shared between the words with respect to their plausibility ratings.


\section{Future Work}
The present study explored the possible constraints on the plausibility of neologisms: as it stands, the results obtained hint at many future research possibilities. For example, grammatical phonotactics constitute the bare minimum for a plausible word, but more weight could be given to the quality of a word’s sound, or, simply, how “fun” it is to pronounce, which is something that a text-based language model would not be set up to replicate. Another possibility implies the presence of a gradient of semantic coherence,  based on a level of “sense of fitness” of the neologism to the given definition. Subjectivity in evaluators also constitutes a matter of focus: do individuals weigh certain aspects of a word more highly than others? What causes such interpersonal variability in judgments, given the inherent structure of words? Could a correlation to an ERP component (such as the N400) be exploited to measure the magnitude of surprisal elicited by each neologism compared to the definition, and would plausibility be positively or inversely correlated with that measurement?

Though the obtained results raise more questions than answers, they also point to a domain of human language experience that combines structure with a currently unspecified degree of flexibility, whose proof will prove challenging to quantify completely.

\bibliographystyle{plainnat}
\bibliography{references}

@inproceedings{pinter2020,
  title={NYTWIT: A dataset of novel words in the New York Times},
  author={Pinter, Yuval and Jacobs, Cassandra L and Bittker, Max},
  booktitle={Proceedings of the 28th International Conference on Computational Linguistics},
  pages={6509--6515},
  year={2020}
}

@inproceedings{wu2025,
  title={How do Language Models Generate Slang: A Systematic Comparison between Human and Machine-Generated Slang Usages},
  author={Wu, Siyang and Sun, Zhewei},
  booktitle={Findings of the Association for Computational Linguistics: EMNLP 2025},
  pages={6536--6559},
  year={2025}
}

@inproceedings{zheng2024,
  title={Neo-bench: Evaluating robustness of large language models with neologisms},
  author={Zheng, Jonathan and Ritter, Alan and Xu, Wei},
  booktitle={Proceedings of the 62nd Annual Meeting of the Association for Computational Linguistics (Volume 1: Long Papers)},
  pages={13885--13906},
  year={2024}
}

@inproceedings{malkin2021,
  title={GPT perdetry test: Generating new meanings for new words},
  author={Malkin, Nikolay and Lanka, Sameera and Goel, Pranav and Rao, Sudha and Jojic, Nebojsa},
  booktitle={Proceedings of the 2021 conference of the north american chapter of the association for computational linguistics: Human language technologies},
  pages={5542--5553},
  year={2021}
}

@inproceedings{ozbal2012,
  title={A computational approach to the automation of creative naming},
  author={{\"O}zbal, G{\"o}zde and Strapparava, Carlo},
  booktitle={Proceedings of the 50th Annual Meeting of the Association for Computational Linguistics (Volume 1: Long Papers)},
  pages={703--711},
  year={2012}
}

@inproceedings{kilicc2012,
  title={Using corpus statistics to evaluate nonce words},
  author={K{\i}l{\i}{\c{c}}, {\"O}zkan},
  booktitle={European Summer School in Logic, Language and Information},
  pages={26--35},
  year={2012},
  organization={Springer}
}

@inproceedings{ciaccio2025,
  title={Evaluating lexical proficiency in neural language models},
  author={Ciaccio, Cristiano and Miaschi, Alessio and Dell’Orletta, Felice},
  booktitle={Proceedings of the 63rd Annual Meeting of the Association for Computational Linguistics (Volume 1: Long Papers)},
  pages={1267--1286},
  year={2025}
}

@misc{hoepli,
  author       = {{Hoepli}},
  title        = {Itanglese},
  howpublished = {Hoepli Italian Dictionary},
  year         = {2012},
  url          = {https://web.archive.org/web/20120306084327/http://dizionari.hoepli.it/Dizionario_Italiano/parola/itanglese.aspx?idD=1&Query=itanglese&lettera=I}
}

@article{giora2004,
  title={Weapons of mass distraction: Optimal innovation and pleasure ratings},
  author={Giora, Rachel and Fein, Ofer and Kronrod, Ann and Elnatan, Idit and Shuval, Noa and Zur, Adi},
  journal={Metaphor and symbol},
  volume={19},
  number={2},
  pages={115--141},
  year={2004},
  publisher={Taylor \& Francis}
}

@article{Szantyka2025,
  title   = {Neologismi a più sfumature: alcune osservazioni sugli e-verbi italiani},
  author  = {Szantyka, Izabela Anna},
  journal = {Roczniki Humanistyczne},
  year    = {2025},
  volume  = {73},
  number  = {5},
  doi     = {10.18290/rh25735.6s},
  url     = {https://doi.org/10.18290/rh25735.6s}
}

@article{magnini2025,
  title={A leaderboard for benchmarking llms on italian},
  author={Magnini, Bernardo and Madeddu, Marco and Resta, Michele and Zanoli, Roberto and Cimmino, Martin and Albano, Paolo and Patti, Viviana},
  booktitle={Proceedings of the Eleventh Italian Conference on Computational Linguistics (CLiC-it 2025)},
  pages={636--646},
  year={2025}
}

\newpage
\appendix
\onecolumn
\section{Appendix}

\subsection{Prompt Used for LLM Generations}

\begin{quote}
\textit{Sei un giovane madrelingua italiano. Genera una nuova parola che non esiste in
italiano per la seguente definizione: [DEFINIZIONE]. Rispondi solo con la parola richiesta.}
\end{quote}

\subsection{GitHub repository}
\textit{\href{https://github.com/MattiaBress001/Computational-Linguistic-Project.git}{GitHub repository}}

\subsection{Images}
\begin{figure*}[h]
  \centering
  \includegraphics[width=\textwidth]{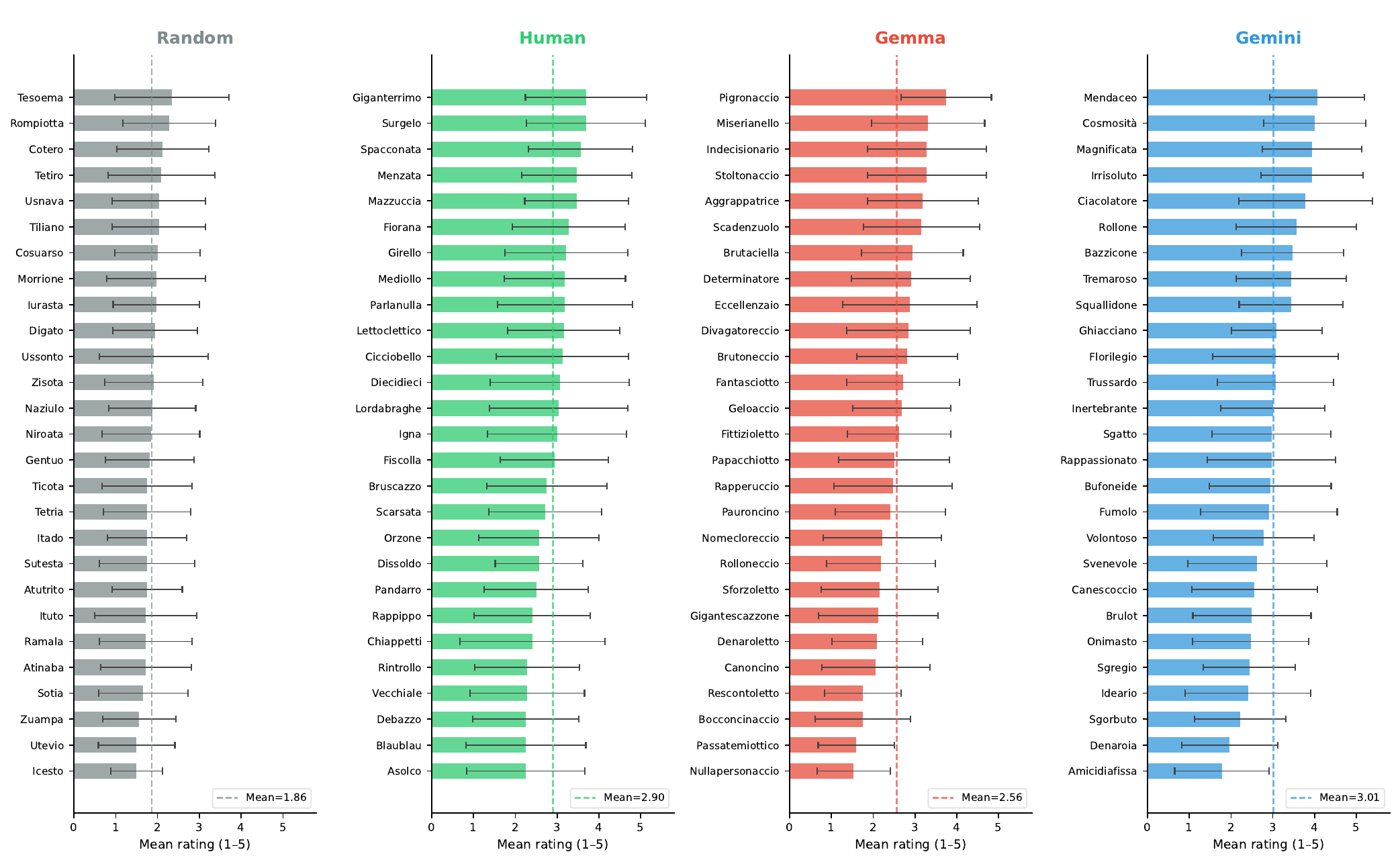}
  \caption{Mean plausibility rating for all 108 words, sorted within each source panel. Error bars indicate $\pm$1 SD. Dashed lines mark the group mean.}
  \label{fig:ranked}
\end{figure*}

\begin{figure*}[t]
  \centering
  \includegraphics[width=\textwidth]{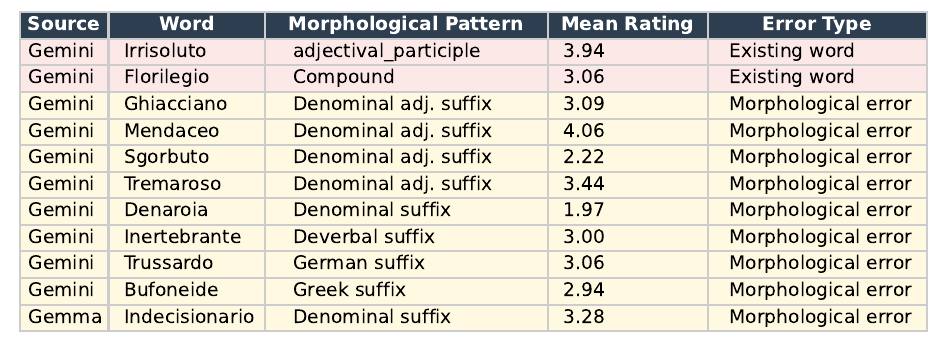}
  \caption{Error analysis for Gemini-generated words. Red rows indicate spurious words (existing Italian dictionary entries); yellow rows indicate morphological errors (ungrammatical use of derivational patterns). One Gemma error is also included.}
  \label{fig:errors}
\end{figure*}

\begin{figure*}[t]
  \centering
  \includegraphics[width=\textwidth]{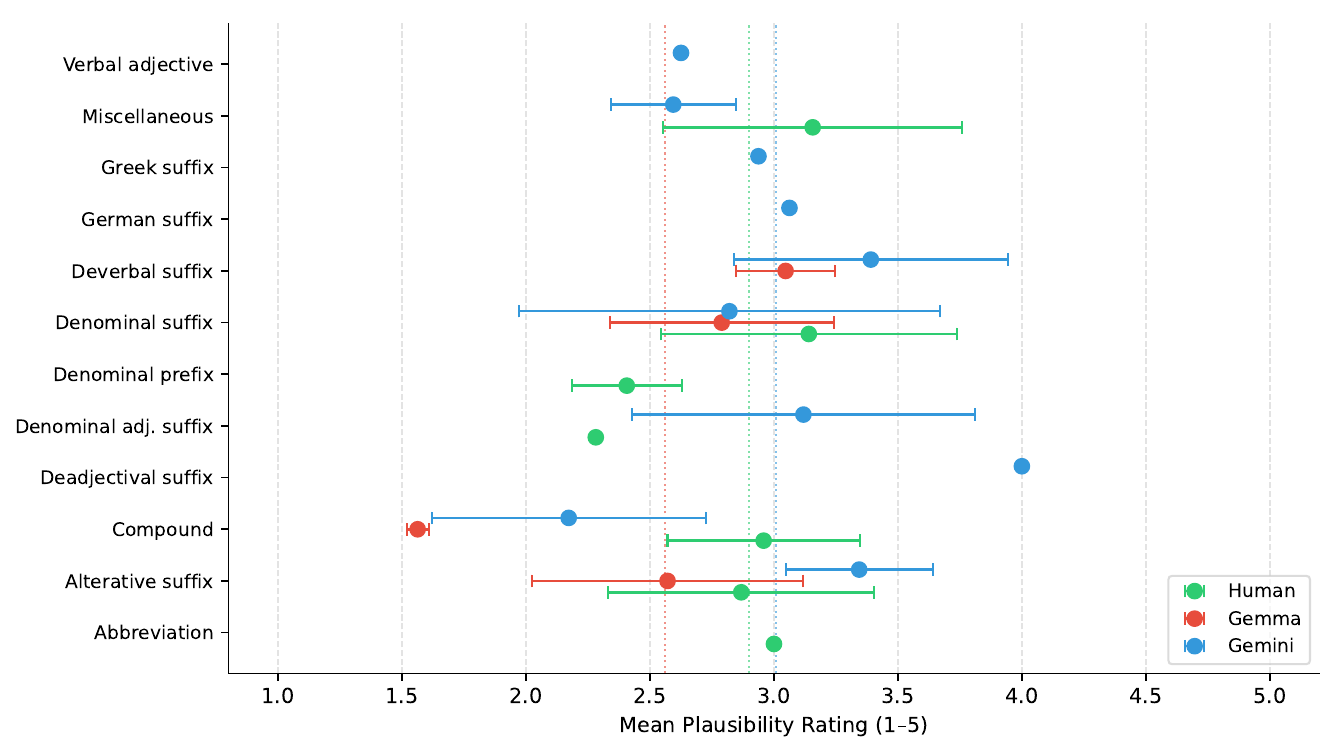}
  \caption{Mean plausibility rating per morphological pattern, grouped by generation source. Error bars indicate $\pm$1 SD. Patterns shared across sources are aligned on the same row for direct comparison. Patterns with $N=1$ have no error bar. Dotted vertical lines mark the group mean for each source.}
  \label{fig:morphstats}
\end{figure*}

\begin{figure*}[t]
  \centering
  \includegraphics[width=1\textwidth]{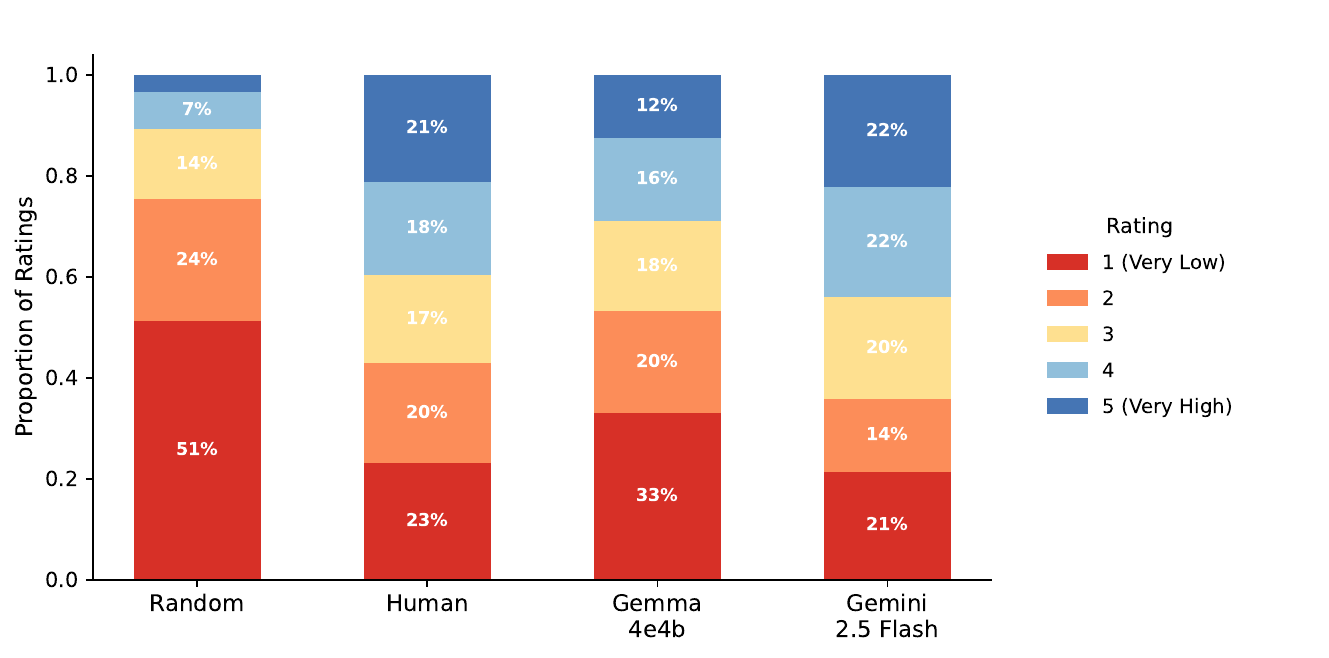}
  \caption{Proportional distribution of Likert ratings (1--5) per word source. Percentages
    below 5\% are not labelled to avoid clutter.}
  \label{fig:ratingdist}
\end{figure*}

\end{document}